%% file: main.tex
\ifdefined\pdftexversion\pdfoutput=1\fi
\documentclass{article}
\expandafter\ifx\csname iflatexml\endcsname\relax\expandafter\newif\csname iflatexml\endcsname\latexmlfalse\fi

\usepackage{graphicx,hyperref}

\iflatexml

\usepackage{float}

\newcommand{\au}[2]{#1\textsuperscript{#2}\quad}
\newcommand{\blogheader}[4]{\title{#1: #2}\author{#3 #4}\maketitle
  \begin{center}Microsoft Research \& Code\textbar AI\\\url{https://aka.ms/GeneralAI}\\
  \textsuperscript{*}Equal contribution \quad \textsuperscript{\textdagger}Corresponding authors\end{center}}
\newenvironment{opening}{\begin{quote}}{\end{quote}}
\newcommand{\openinglinks}[2]{\begin{center}Project Page: \href{#1}{#1}\\Code: \href{#2}{#2}\end{center}}
\newcommand{\link}[2]{\href{#1}{#2}}
\newcommand{\gap}[1]{}
\newcommand{\sectiontitle}[2]{\section*{#1}\label{#2}}
\newcommand{\sectionwithstatement}[3]{\section*{#1}\label{#2}\begin{center}\textit{#3}\end{center}}
\newcommand{\methodtitle}[2]{\section*{#1}\label{#2}}
\newenvironment{prose}{}{}
\newcommand{\subtitle}[1]{\subsection*{#1}}
\newcommand{\blogfigure}[3]{\begin{figure}[H]\centering\includegraphics[width=\linewidth]{#1}\caption{#2}\label{#3}%
  \end{figure}}
\newcommand{\tasks}[2]{\subsection*{#1}\begin{itemize}#2\end{itemize}}

\else

\usepackage[paperwidth=828pt,paperheight=1171pt,hmargin=96pt,top=108pt,bottom=132pt,footskip=60pt]{geometry}
\ifdefined\XeTeXversion\def\unicodetex{}\fi
\ifdefined\directlua\def\unicodetex{}\fi
\ifdefined\unicodetex\else\usepackage[T1]{fontenc}\fi
\usepackage{XCharter}
\usepackage[sfdefault]{inter}
\ifdefined\unicodetex
\newcommand{\tracked}[2]{{\addfontfeature{LetterSpace=\the\numexpr#1/10\relax}#2}}
\else
\usepackage[scaled=0.88]{DejaVuSansMono}
\usepackage[kerning=true]{microtype}
\SetExtraKerning[unit=1em]{encoding=T1, family={Inter-TLF,Inter-LF,Inter-TOsF,Inter-OsF}}{- = {-60,-60}}
\newcommand{\tracked}[2]{\textls[#1]{#2}}
\fi
\usepackage{xcolor,calc,changepage,enumitem,fancyhdr,fontawesome5,caption}
\usepackage[normalem]{ulem}
\usepackage[skins]{tcolorbox}
\definecolor{page}{HTML}{FBFBF9}  \definecolor{ink}{HTML}{111111}  \definecolor{ink2}{HTML}{4A4944}
\definecolor{muted}{HTML}{77756F} \definecolor{accent}{HTML}{256ABF} \definecolor{quote}{HTML}{F0EFEB}
\definecolor{rule}{HTML}{C0C0BF}
\hypersetup{colorlinks=true, linkcolor=accent, citecolor=accent, urlcolor=accent,
  pdftitle={Agensh 1.5: Advancing the Cost-Performance Pareto Frontier with Multi-Agent Intelligence},
  pdfauthor={Ting Song, Zhihao Zhan, Li Dong, Shundi Wu, Maoquan Wang, Hanze Dong, Xinxing Xu, Shaohan Huang, Rao Fu,
    Shengyu Fu, Yan Xia, Furu Wei}}
\pagecolor{page}
\AtBeginDocument{\color{ink}}

\newlength{\px}
\newlength{\side}\AtBeginDocument{\setlength{\side}{0.08\textwidth}}
\newcommand{\size}[2]{\fontsize{#1\px}{#2\px}\selectfont}

\newcommand{\gap}[1]{\vspace{#1\px plus #1\px minus .4\dimexpr#1\px\relax}}
\newcommand{\sectionbreak}{\par\vskip 0pt plus .2\textheight\penalty-100\vskip 0pt plus -.2\textheight\relax}
\fancypagestyle{first}{\fancyhf{}\fancyfoot[C]{\textcolor{muted}{\size{13}{18}\thepage}}%
  \fancyfoot[L]{\begin{minipage}[b]{0.4\textwidth}{\color{rule}\rule{0.3\textwidth}{0.5pt}}\\[4pt]%
    \textcolor{muted}{\size{14.5}{23.2}Technical blog}\end{minipage}}}

\newcommand{\link}[2]{\href{#1}{\uline{#2}}}

\newcommand{\au}[2]{\mbox{#1\textsuperscript{\textcolor{muted}{#2}}}\hspace{.84em}}
\newcommand{\blogheader}[4]{\thispagestyle{first}\vspace*{10\px}%
  {\centering
  \begin{minipage}{\linewidth}\centering\color{ink}\bfseries\size{43}{48}\tracked{-30}{\textcolor{accent}{#1}: #2}\par
  \end{minipage}\par
  \gap{64}
  {\size{19}{30}#3\unskip\\#4\unskip\par}
  \vspace{4\px}
  {\color{ink2}\size{18}{28}Microsoft Research \& Code\textbar AI\\
    \link{https://aka.ms/GeneralAI}{https://aka.ms/GeneralAI}\par}
  \vspace{2\px}
  {\color{muted}\size{15}{23}\textsuperscript{*}Equal contribution\hspace{1em}\textsuperscript{\textdagger}Corresponding
    authors\par}}
  \gap{64}}

\newtcolorbox{opening}{enhanced, width=\textwidth-2\side, center, colback=quote, colframe=quote, boxrule=0pt,
  arc=14\px, left=74\px, right=30\px, top=22\px, bottom=22\px, boxsep=0pt, before skip=0pt, after skip=0pt,
  fontupper={\rmfamily\color{ink2}\size{18}{29.7}\raggedright},
  overlay={\node[anchor=north west, inner sep=0pt, text=muted, font=\rmfamily\size{64}{64}]
    at ([xshift=16.5pt, yshift=-7.5pt]frame.north west) {``};}}
\newcommand{\openinglinks}[2]{\par\vspace{.7em}{\centering\faHome\ Project Page: \link{#1}{#1}\\
  \faGithub\ Code: \link{#2}{#2}\par}}

\newcommand{\sectionheading}[1]{{\centering\color{ink}\bfseries\size{26}{34}\tracked{-20}{#1}\par}}
\newcommand{\sectiontitle}[2]{\sectionbreak\gap{64}\phantomsection\label{#2}\sectionheading{#1}\nopagebreak\gap{40}}
\newlength{\stw}
\newcommand{\statementfont}{\rmfamily\itshape\color{ink2}\size{19}{27.5}}
\newcommand{\statement}[2]{\settowidth{\stw}{\statementfont #2}%
  \ifdim\stw>\dimexpr\linewidth-48\px\relax\setlength{\stw}{\linewidth-48\px}\fi
  \par{\centering\begin{minipage}{\stw+48\px}\centering{\color{rule}\rule{\linewidth}{0.75pt}}\par\vspace{12\px}%
  {\statementfont #2\par}\ifx*#1\vspace{12\px}{\color{rule}\rule{\linewidth}{0.75pt}}\par\fi\end{minipage}\par}%
  \nopagebreak\gap{56}}
\newcommand{\sectionwithstatement}[3]{\sectionbreak\gap{64}\phantomsection\label{#2}\sectionheading{#1}%
  \nopagebreak\vspace{14\px}\statement.{#3}}
\newcommand{\methodtitle}[2]{\sectionbreak\gap{64}\phantomsection\label{#2}\statement*{#1}}

\newenvironment{prose}{\par\begin{adjustwidth}{\side}{\side}\color{ink2}\size{16.5}{26.4}%
  \setlength{\parskip}{14\px plus 7\px}\raggedright}{\end{adjustwidth}\par\gap{20}}
\newcommand{\subtitle}[1]{\par\gap{16}{\color{ink}\bfseries\size{19}{26}\tracked{-10}{#1}\par}\nopagebreak\vspace{-6\px}}

\DeclareCaptionLabelFormat{blog}{#1~#2.}
\DeclareCaptionFont{blogsize}{\size{14.5}{23.2}}
\DeclareCaptionFont{ink}{\color{ink}}
\DeclareCaptionFont{inktwo}{\color{ink2}}
\newcommand{\blogfigure}[3]{\par\noindent\begin{minipage}{\linewidth}
  \includegraphics[width=\linewidth]{#1}\captionof{figure}{#2}\label{#3}\end{minipage}\par\gap{40}}

\makeatletter
\renewcommand{\@biblabel}[1]{\makebox[2.4em][l]{\textcolor{muted}{[#1]}}}
\renewenvironment{thebibliography}[1]{\sectiontitle{\refname}{sec:references}\noindent\begin{minipage}{\linewidth}%
  \begin{adjustwidth}{\side}{\side}\color{ink2}\size{14.5}{23.2}\raggedright
  \begin{list}{\@biblabel{\@arabic\c@enumiv}}{\setlength{\leftmargin}{2.4em}\setlength{\labelwidth}{2.4em}%
    \setlength{\labelsep}{0pt}\setlength{\itemsep}{10\px}\setlength{\parsep}{0pt}\setlength{\topsep}{0pt}%
    \usecounter{enumiv}\let\p@enumiv\@empty\renewcommand\theenumiv{\@arabic\c@enumiv}}}%
  {\end{list}\end{adjustwidth}\end{minipage}}
\makeatother

\newcommand{\tasks}[2]{\par\noindent\begin{minipage}{\linewidth}{\color{ink}\size{19}{26}\bfseries\tracked{-10}{#1}\par}%
  \gap{10}\begin{itemize}[leftmargin=1.2em, itemsep=0pt, topsep=0pt, parsep=0pt, label=\textbullet]\color{ink2}%
  \size{16.5}{26.4}#2\end{itemize}\end{minipage}\par\gap{30}}

\fi

\begin{document}
\input{sections/header}
\input{sections/opening}
\input{sections/pareto}
\input{sections/comparison}
\input{sections/method}

\input{sections/references}
\input{sections/appendix}
\end{document}

%% file: sections/header.tex
\blogheader{Agensh 1.5}{Advancing the \mbox{Cost-Performance}\\Pareto Frontier with \mbox{Multi-Agent} Intelligence}
  {\au{Ting Song}{*}\au{Zhihao Zhan}{*}\au{Li Dong}{\textdagger}\au{Shundi Wu}{}\au{Maoquan Wang}{}\au{Hanze Dong}{}}
  {\au{Xinxing Xu}{}\au{Shaohan Huang}{}\au{Rao Fu}{}\au{Shengyu Fu}{}\au{Yan Xia}{\textdagger}\au{Furu Wei}{\textdagger}}

%% file: sections/opening.tex
\begin{opening}
Releasing Agensh 1.5, our latest \textit{scalable, self-organized} multi-agent harness.\par\vspace{.7em}
Our most exciting finding is that Agensh 1.5 pushes forward the \textit{cost-performance Pareto frontier} at scale.
This adds another perspective to the finding in Agensh 1.0 \cite{agensh}: the number of agents is a new dimension of
test-time scaling.
\openinglinks{https://aka.ms/Agensh-v1-5}{https://github.com/microsoft/Agensh}
\end{opening}

%% file: sections/pareto.tex
\sectionwithstatement{Advancing Cost-Performance Pareto Frontier at Scale}{sec:pareto}{Under a controlled budget,
Agensh 1.5 improves the cost-performance Pareto frontier with multi-agent intelligence.}

\blogfigure{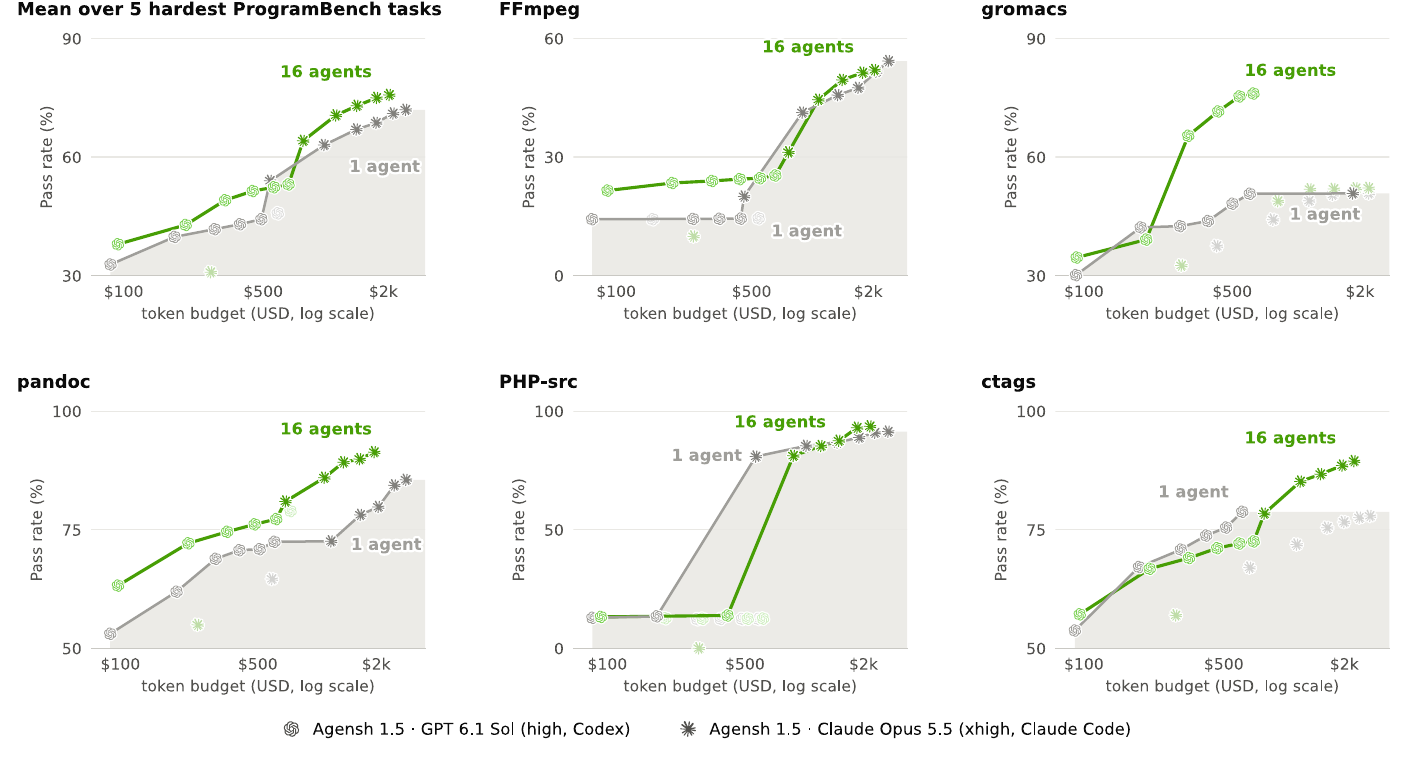}{16 agents performance (green), compared with single agent cost-performance
Pareto frontier (gray), calculated from token budget and test-pass rate on the five hardest ProgramBench
\cite{programbench} tasks, with Claude Opus 5.5 and GPT 6.1 Sol agents.}{fig:pareto-shared}

\blogfigure{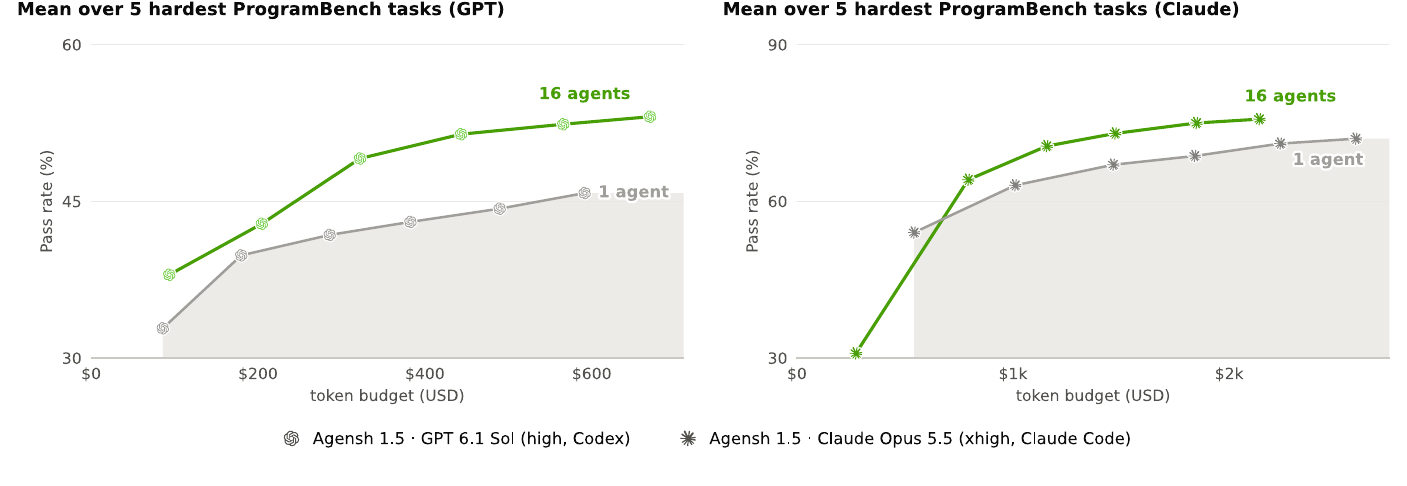}{16 agents average performance by model, compared with single agent
cost-performance Pareto frontier.}{fig:pareto-mean}

\begin{prose}
Agensh 1.0 \cite{agensh} showed that multi-agent scaling represents
a new dimension of test-time scaling, which scales collective intelligence with parallel compute. \textbf{Agensh 1.5
further shows that scaling multi-agent systems pushes the cost-performance Pareto frontier at scale.} On complex
long-horizon tasks, multi-agent systems are faster, stronger, and even more economical.

We evaluate on the five hardest ProgramBench \cite{programbench} tasks (\texttt{FFmpeg}, \texttt{gromacs},
\texttt{pandoc}, \texttt{PHP-src}, \texttt{ctags}) with Claude Opus 5.5 (xhigh, Claude Code harness) and GPT 6.1 Sol
(high, Codex harness), each running a single agent or a team of 16 agents. Every run gets the same 96 agent-hours
(1 agent for 96h, 16 agents for 6h), and we calculate the cost-performance Pareto frontiers based on the test-pass rate
and the token budget spent at each one-sixth agent-hour checkpoint (every 16h for 1 agent, 1h for 16 agents).

Across the five hardest ProgramBench tasks, the multi-agent Pareto frontier generally sits above the single agent,
often by a wide margin. Averaged over the five tasks, the picture is even clearer: apart from the single agent's first
checkpoints, every point on the frontier is a team of 16 agents. While pushing frontier intelligence, multi-agent
systems lower both the time and cost of reaching a given performance.
\end{prose}
\gap{46}

\blogfigure{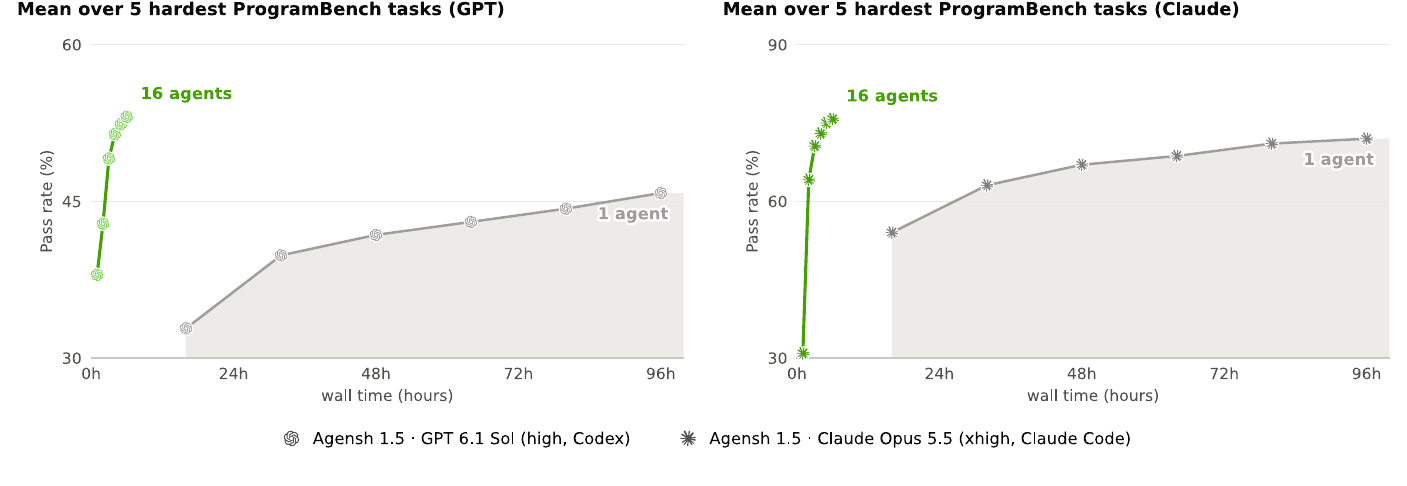}{16 agents average performance by model, compared with single agent
time-performance Pareto frontier.}{fig:pareto-time}

%% file: sections/comparison.tex
\sectionwithstatement{Comparing Agensh 1.5 and Agensh 1.0}{sec:comparison}{Agensh 1.5 generally improves
performance.}

\blogfigure{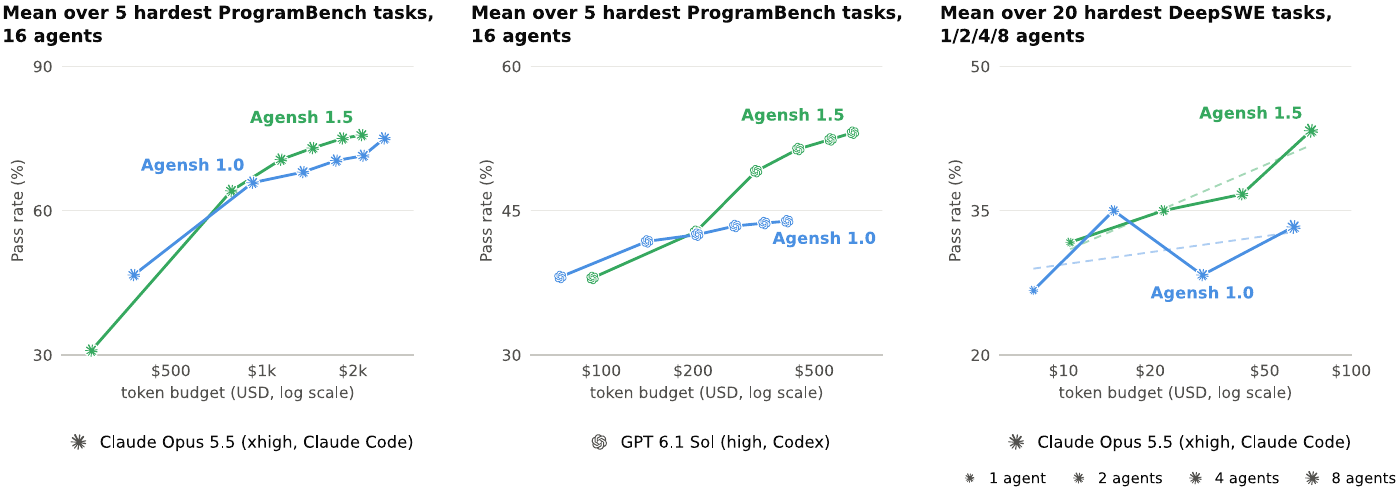}{Agensh 1.5 generally outperforms Agensh 1.0 on the five hardest ProgramBench
\cite{programbench} tasks and the 20 hardest DeepSWE \cite{deepswe} tasks (listed in the
\hyperref[sec:appendix]{Appendix}).}{fig:comparison}

\begin{prose}
\textbf{Agensh 1.5 generally outperforms Agensh 1.0 on both ProgramBench and DeepSWE.} On the five hardest
ProgramBench tasks, both versions run 16 agents for 6h with Claude Opus 5.5 (xhigh, Claude Code harness) or GPT 6.1
Sol (high, Codex harness), and each dot marks the mean test-pass rate and the mean token budget spent per task at each
hour. With GPT 6.1 Sol, at the same token budget Agensh 1.5 reaches higher pass rates starting from \$200. With Claude
Opus 5.5, Agensh 1.0 starts faster, but from the third hour on Agensh 1.5 reaches higher pass rates at lower cost,
finishing at 75.7\% (\$2,140 per task) against 75.0\% (\$2,542). On the 20 hardest DeepSWE tasks, both versions run 1,
2, 4, and 8 agents for a fixed 1.5h with Claude Opus 5.5 (xhigh, Claude Code harness), and we report the pass rate and
token budget averaged over 3 seeds: Agensh 1.5 performs better than Agensh 1.0 with larger team sizes, reaching 43.3\%
against 33.3\% with 8 agents, indicating a better scaling of the multi-agent system.
\end{prose}

%% file: sections/method.tex
\methodtitle{Agensh 1.5 Method}{sec:method}

\blogfigure{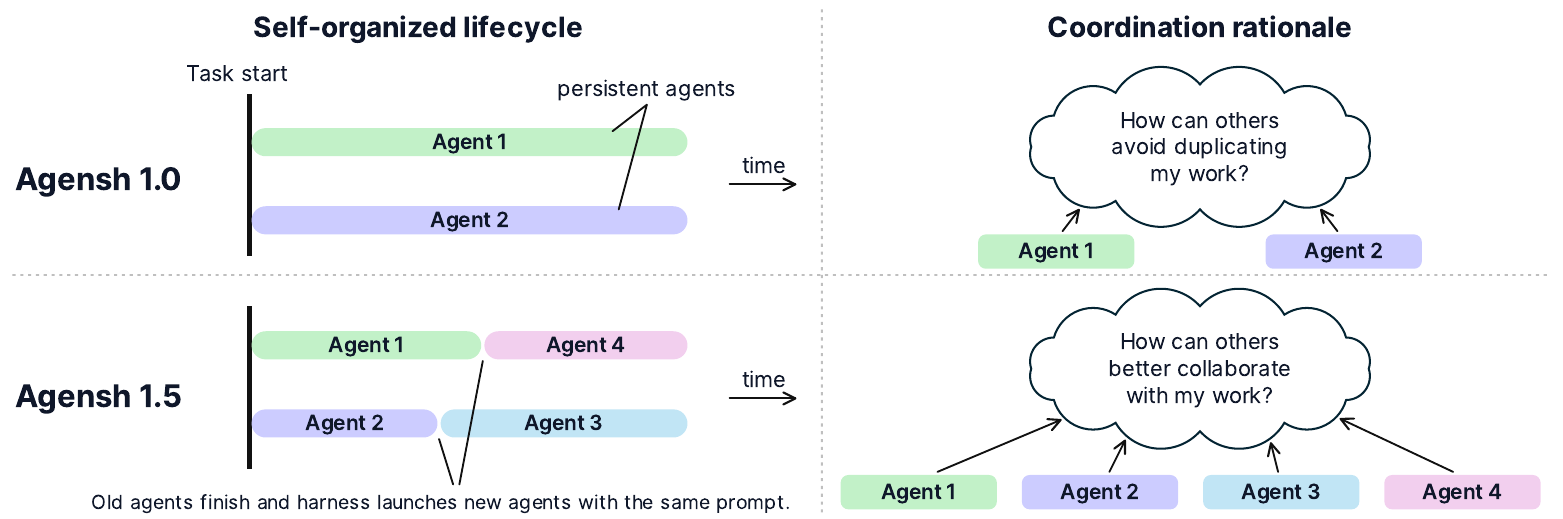}{Agensh 1.5 method updates compared to 1.0. Left: lifecycle update. In 1.0,
every agent persists for the whole task; in 1.5, each agent organizes its own lifecycle by deciding when to finish, and
the harness then launches a new agent in its place. Right: coordination update. In 1.0, agents coordinate so that
others avoid duplicating their work; in 1.5, we expand this scope by allowing agents to send others suggestions based on
their own work.}{fig:method}

\begin{prose}
\subtitle{Recap: Agensh 1.0}
Agensh 1.0 \cite{agensh} is a self-organized multi-agent
organization harness without a central orchestrator. Every agent receives the same prompt and runs the same cooperation
loop concurrently and asynchronously. In each iteration of the loop, an agent discovers and claims an unfinished
sub-task for the team, takes action on it, and merges the result into the team's progress. The loop runs on a
lightweight organization infrastructure with three components: a shared \link{https://about.gitea.com/}{Gitea}
workspace, a \link{https://mattermost.com/}{Mattermost} message interface, and a shared context. The harness is built on
top of an arbitrary agentic loop for each agent, and it currently supports
\link{https://github.com/github/copilot-cli}{Copilot}, \link{https://github.com/openai/codex}{Codex},
\link{https://github.com/anthropics/claude-code}{Claude Code}, and \link{https://github.com/earendil-works/pi}{Pi}.

\subtitle{Agensh 1.5 Self-Organized Lifecycle}
In Agensh 1.0, every agent persists for the whole task. It keeps one session from its kickoff to the deadline: an idle
detector prompts an agent to continue working, which returns it to the same accumulated context. On long-horizon
tasks, we observe that persistent agents tend to remain anchored to their starting point. They mostly make incremental
refinements to the area they first claimed, while unfinished work elsewhere, often more critical to the goal, receives
less attention.

\textit{Agensh 1.5 lets each agent organize its own lifecycle.} An agent decides when to finish its session. Once it has
completed its claimed work or explicitly handed it over to a peer, it commits its code, publishes its durable findings
to the shared context, and retires. A new agent with a fresh context then takes its place and starts from the
organization's current state, which consists of the integrated work in the shared workspace and the findings
accumulated in the shared context. The number of concurrent agents therefore stays constant, while the length of each
session is set by the agent's own judgment of when its work is complete.

A new agent is not anchored to its earlier contribution. It therefore avoids the incremental refinement that
persistent agents fall into. The idea of moving history and knowledge from agent context to organization state keeps
the organization pursuing the critical unfinished work, which further benefits long-horizon scaling.

\subtitle{Agensh 1.5 Peer Co-Organization via Suggestions}
In Agensh 1.0, each agent is told to focus on the work it has claimed, and coordination mostly keeps agents from
duplicating each other's work. We observe that an agent's scope is therefore bounded by its own claims. An agent can
learn something essential to the whole project by exploring the shared workspace from its own perspective, but when
the area it concerns belongs to a peer, the agent neither changes it nor tells the owner, and the problem remains in
the project.

\textit{Agensh 1.5 expands the scope of coordination with suggestions.} An agent may find an improvement to an area it
does not own and publish it as a suggestion on the shared context, where every agent sees it. The owner of the area
responds: it adopts the suggestion, or it answers the author with the reason it does not. Claim ownership is unchanged,
but knowledge now crosses claim boundaries, and each suggestion ends in either a change or a reasoned answer. The
rationale of inter-agent organization thus widens from “how can others avoid duplicating my work?” to “how can others
better collaborate with my work?”, extending self-organization to peer co-organization.
\end{prose}

%% file: sections/appendix.tex
\sectiontitle{Appendix}{sec:appendix}
\begin{prose}
\tasks{The Five Hardest ProgramBench Tasks \cite{programbench}, in Figures~\ref{fig:pareto-shared}--\ref{fig:comparison}}{
  \item FFmpeg
  \item gromacs
  \item pandoc
  \item PHP-src
  \item ctags
}
\tasks{The 20 Hardest DeepSWE Tasks \cite{deepswe}, in Figure~\ref{fig:comparison}}{
  \item vulture-persistent-analysis-cache
  \item koota-query-predicates
  \item happy-dom-deterministic-intersectionobserver
  \item awilix-async-container-initialization
  \item ink-grid-box-layout
  \item obsidian-linter-link-format-conversion
  \item oxvg-structural-selector-preservation
  \item koota-pair-relation-tracking
  \item testem-bail-on-test-failure
  \item prometheus-transactional-reload-status
  \item meriyah-explicit-resource-declarations
  \item pest-character-class-coalescing
  \item helm-array-merge-strategies
  \item sqlfmt-create-table-ddl-formatting
  \item effect-sse-httpapi-streaming
  \item updo-policy-alerting
  \item termenv-preserve-ansi-resets
  \item bandit-structured-nosec-directives
  \item gql-incremental-graphql-delivery
  \item obsidian-linter-auto-table-of-contents
}
\end{prose}